\documentclass[letterpaper]{article} 
\usepackage{aaai2027}  
\nocopyright  
\usepackage[hyphens]{url}  
\usepackage{graphicx} 
\usepackage{natbib}  
\usepackage{caption} 
\usepackage{algorithm}
\usepackage{algorithmic}

\usepackage{newfloat}
\usepackage{listings}
\DeclareCaptionStyle{ruled}{labelfont=normalfont,labelsep=colon,strut=off} 
\floatstyle{ruled}
\newfloat{listing}{tb}{lst}{}
\floatname{listing}{Listing}

\usepackage{booktabs}

\usepackage{amsmath}
\usepackage{amssymb}
\usepackage{multirow}
\usepackage{xcolor}
\usepackage{enumitem}
\usepackage{colortbl}
\title{Memoria: Memory-Augmented Test-Time Prompt Repair for \\ Compositional Video Generation}
\author{
    Hohei Chan\textsuperscript{\rm 1,2}\thanks{These authors contributed equally.}\thanks{This work was conducted during the author's internship at KlingAI Research.},
    Mingxuan Zhu\textsuperscript{\rm 2,3}\footnotemark[1],
    Shiyuan Liu\textsuperscript{\rm 2}, \\
    Yuanxing Zhang\textsuperscript{\rm 2},
    Mengchen Zhao\textsuperscript{\rm 1}\thanks{Corresponding Author}
}
\affiliations{
    \textsuperscript{\rm 1}South China University of Technology\\
    \textsuperscript{\rm 2}KlingAI Research\\
    \textsuperscript{\rm 3}Shanghai Jiao Tong University
}

\begin{document}

\maketitle

\begin{abstract}
Recent video generators produce visually compelling clips but remain unreliable at following compositional instructions involving multiple interacting elements. One key contributing factor is prompt-form sensitivity: semantically equivalent prompts can elicit substantially different responses from the same frozen generator. 
Existing methods either rewrite prompts without observing the generated video or diagnose each video without storing reusable repair experience in an explicit external memory. We introduce Memoria, a memory-augmented framework that exploits recurring repair patterns across related failure conditions by formulating test-time prompt repair as cross-sample experience accumulation. Memoria uses temporally localized diagnosis, induces condition-qualified experience from before--after repair evidence, and consolidates repeatedly supported directions into memory rules while withholding conflicting evidence. At inference, it applies only rules whose conditions match a newly diagnosed failure. Across T2V and I2V benchmarks, Memoria consistently improves compositional instruction following, with relative gains of up to 16.7\% and 26.0\%, respectively, over the strongest evaluated prompt enhancement baseline in each setting.
\end{abstract}

\section{Introduction}
\label{sec:introduction}

Recent video generation models can synthesize visually compelling and temporally coherent clips from text prompts and reference images~\cite{brooks2024video,blattmann2023stable,guo2023animatediff,kong2024hunyuanvideo,wan2025wan}, yet they remain unreliable at executing user-specified event sequences that involve multiple entities, state changes, or temporally ordered actions~\cite{sun2025t2v,liu2024evalcrafter,wu2025mind,fu2026latent}.
Prompt-form sensitivity further compounds this problem: prompts with the same underlying intent can yield substantially different outcomes depending on how explicitly they describe the entities, actions, temporal relations, and visual constraints involved.
Video prompt enhancement must therefore translate underspecified user queries into semantically faithful, sufficiently detailed, and generator-aligned instructions, so that a frozen generator can render the intended events without distortion.

Bridging this gap is challenging in three ways.
First, generation success depends not only on what is requested, but also on how the request is expressed. Within a single input, small changes in wording or event organization can substantially affect whether the intended compositional event is reliably realized~\cite{fan2025instancecap,zhu2026vari}.
Second, the effectiveness of an enhanced prompt cannot be reliably assessed in the text space alone. It must ultimately be grounded in the generated video, which reveals whether the intended event was realized and whether the enhancement introduced degradation in other dimensions~\cite{cheng2025vpo,ji2025prompt,liu2026improving,xu2026visionreward}.
Third, a rewriting strategy that works for one input may not work for another. Enhancement is conditioned on the semantic, temporal, and compositional structure of the input rather than governed by a universal rewriting rule, so a strategy that succeeds under one structure may be ineffective under another, while rediscovering suitable strategies independently for every input leads to repeated trial and error~\cite{yang2026scmapr}.

\begin{figure*}[t]
\centering
\includegraphics[width=\textwidth]{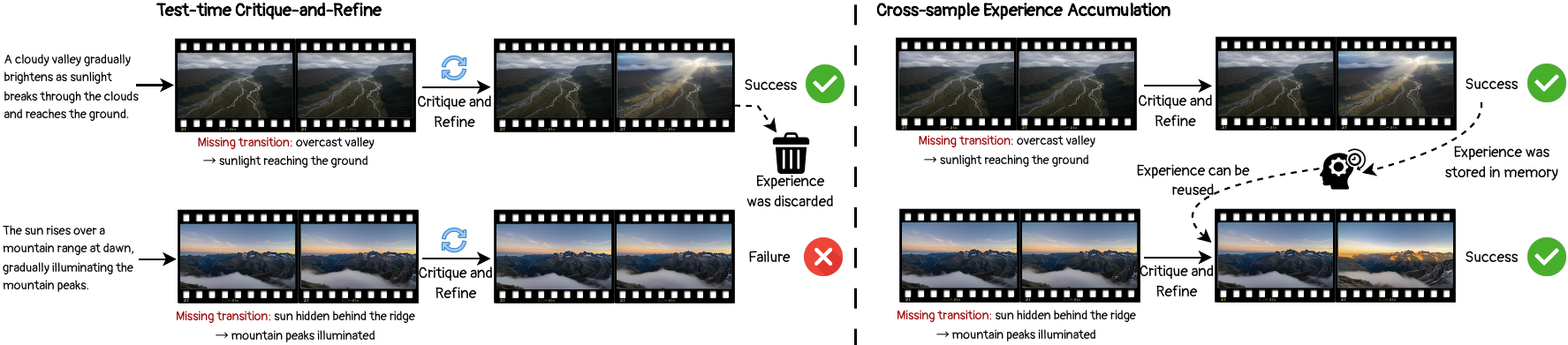}
\caption{Conventional critique-and-refine agents solve each request independently: successful repairs may fix the current video, but the resulting experience is not retained for later inputs with related failure conditions. Memoria stores condition-qualified repair experience and reuses it to guide future repairs across related conditions.}
\label{fig:motivation}
\vspace{-0.5em}
\end{figure*}

Existing methods address different parts of these challenges, but do not connect them into a unified enhancement process. 
Feedforward prompt rewriters learn reusable mappings from user queries to generator-aligned prompts through supervised learning or preference optimization~\cite{cheng2025vpo,ji2025prompt,jia2026cape}. 
Such methods capture general prompt-formulation priors and can mitigate expression sensitivity across inputs. 
However, because rewriting occurs before generation, they cannot observe which event actually failed or verify whether the enhancement improved the video without introducing new degradation. 
Their generalization is therefore based on offline prompt priors rather than repair strategies conditioned on observed failures.
Test-time critique-and-refine agents instead diagnose the generated video and revise its prompt~\cite{long2026vista,huang2026genmac,song2026vqqa,zhao2026p}. 
They gain access to video-grounded feedback and can adapt the enhancement to the current input. 
However, this adaptation remains instance-specific: once an input has been processed, the diagnosis is discarded.
Consequently, even when future inputs exhibit similar conditions, the agent must rediscover suitable strategies.

Such structure-conditioned prompt sensitivity is not entirely arbitrary: related semantic, temporal, or compositional structures often exhibit recurring responses to similar rewriting strategies. This suggests that repair experience from one input can benefit future inputs with similar conditions.
Based on this insight, we formulate test-time video prompt repair as cross-sample experience accumulation and introduce \textbf{Memoria}. Memoria first uses \textbf{Agentic Diagnosis} to produce temporally localized, tool-grounded failure reports anchored to the original user intent. 
It then applies \textbf{Comparative Experience Induction} to compare diagnoses before and after each repair and record how the repair affects the target failure and other quality dimensions under a fixed condition schema.
Finally, \textbf{Contradiction-Aware Consolidation} compresses the raw experiences into a compact Repair Memory by promoting repeatedly supported directions into rules while withholding uncertain or conflicting raw evidence from deployment. Because deployed rules are keyed by diagnosed failure conditions rather than by user-query surface features, Memoria repairs each new input by first observing which failure actually occurs and then matching that failure against reliable memorized rules, so that a frozen language model produces repaired prompts for unseen inputs without parameter updates. Our main contributions are as follows:
\begin{enumerate}
\item We formulate test-time prompt repair for compositional video generation as cross-sample experience accumulation, enabling a repair memory built on exploration inputs to guide held-out inputs.

\item We introduce Memoria, which combines temporally grounded Agentic Diagnosis, Comparative Experience Induction, and Contradiction-Aware Consolidation to convert observed repair traces into a compact Repair Memory that a language model consults after diagnosing each new failure.

\item Experiments show relative gains of 16.7\% and 26.0\% in TC-Bench TCR for T2V and I2V, respectively, and 5.0\% in StoryEval event-level story completion over the strongest evaluated prompt enhancement baseline in each setting.
\end{enumerate}

\section{Related Work}

\paragraph{Feedforward Prompt Enhancement.}
A common approach is to improve the instruction before using feedback from the generated video.
One line originates in text-to-image prompt optimization, where early prompt optimizers adapt user inputs to a target generator's preferred phrasing~\citep{hao2023optimizing,cao2023beautifulprompt,chen2024tailored,manas2024improving}.
Video-specific prompt enhancement further explores learned preference optimization, retrieval-based modifier selection, reward-guided rewriting, and captioner-anchored conditioning alignment~\citep{cheng2025vpo,gao2025devil,ji2025prompt,jia2026cape}.
SCMAPR iteratively reviews prompt-level plans through routing, policy generation, semantic verification, and revision, but its feedback remains prompt-side~\citep{yang2026scmapr}.
These methods internalize useful rewriting patterns or prompt-side refinement policies~\citep{huang2026skillpe}, but their generalization is not based on diagnosed failures in the generated video.
They cannot verify whether a rewrite repaired the failure or accumulate deployment-time video repair evidence for future diagnosed failures in real-world deployments.

\begin{figure*}[t]
\centering
\includegraphics[width=0.98\textwidth]{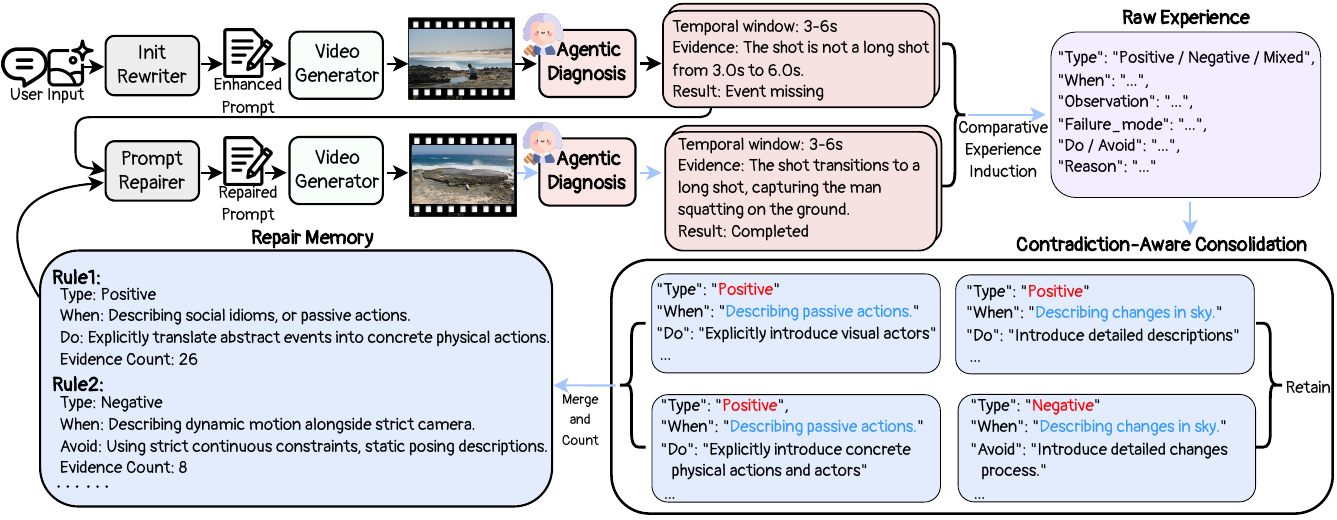}
\caption{Overview of \textbf{Memoria}. The Initial Rewriter produces a base instruction and Agentic Diagnosis generates a temporally grounded failure report. During exploration, the Prompt Repairer may act from the diagnosis without an existing rule to collect paired evidence. During inference, it acts only when a reliable memory rule matches. A second exploration diagnosis supports Comparative Experience Induction and Contradiction-Aware Consolidation, while $\mathcal{M}$ remains frozen at inference. At consolidation, condition-compatible experiences with consistent directions are counted and promoted to $\mathcal{M}$ once their support reaches $n_{\min}$. Unresolved opposing directions remain in $\mathcal{S}_{\mathrm{tmp}}$ until further evidence permits resolution. \textbf{Black arrows} denote operations used during both stages, whereas \textbf{blue arrows} denote exploration-only operations.}
\label{fig:pipeline}
\vspace{-0.5em}
\end{figure*}

\paragraph{Test-time Critique-and-Refine Agents.}
Test-time refinement follows the broader idea that models can improve outputs by critiquing and revising their own attempts~\citep{madaan2023self,gou2024critic}.
In video generation, these systems differ mainly in how they obtain and operationalize feedback.
VQQA turns dynamically generated visual questions and VLM answers into semantic gradients for black-box prompt optimization~\citep{song2026vqqa}.
VISTA decomposes the user idea into a temporal plan, selects a winning generation through pairwise comparison, and uses specialized critics plus a reasoning agent to rewrite the prompt for the next iteration~\citep{long2026vista}.
GenMAC uses a design--generation--redesign workflow in which specialized agents verify videos and revise prompts, layouts, and guidance settings for compositional prompts~\citep{huang2026genmac}.
RAPO++ closes the loop between generation, automatic multi-source video evaluation, feedback-guided prompt rewriting, and trajectory distillation into a prompt rewriter~\citep{gao2025rapo++}.
Its experience is absorbed parametrically rather than retained as explicit, queryable repair records.
These methods make test-time repair substantially more adaptive than feedforward rewriting, but their retained experience is either confined to the current candidate pool or distilled into a generic prompt rewriter.
They do not maintain an explicit failure-indexed external repair memory that can be queried after diagnosing a new video.
As a result, recurring failures across future inputs are not treated as auditable evidence for a reusable, condition-indexed repair policy.

\paragraph{Experience-accumulating LLM Agents.}
Outside video generation, experience-accumulating agents can be roughly grouped into three lines.
Reflection-style methods summarize past successes or failures into textual lessons that guide future attempts~\citep{zhao2024expel,shinn2023reflexion,park2023generative}.
Recent multimodal agents further explore failure-aware decision making and localized recovery from multi-step interaction trajectories~\citep{chen2026learning,xu2026dart}.
Skill and workflow memory methods store reusable action routines or strategy patterns distilled from prior trajectories~\citep{wang2023voyager,wang2024agent,zhang2025agentic}.
Long-context memory systems study how agents can manage, retrieve, or index accumulated experience under finite context budgets~\citep{packer2023memgpt,wang2026memex,dai2026recmem}.
These frameworks show that experience can improve future agent behavior, but their stored knowledge is usually organized as skills, workflows, or long-context traces rather than localized, dimension-resolved video repair evidence.

Existing work has explored prompt-side refinement, output-grounded test-time repair, and experiential memory separately. Memoria studies their underexplored intersection by converting temporally localized video failures and paired repair outcomes into a selectively reusable, failure-indexed prompt-repair memory.

\section{Methodology}

\subsection{Overview and Problem Setup}
\label{sec:overview}

We propose \textbf{Memoria} (\textbf{Me}mory-aug\textbf{m}ented vide\textbf{o} prompt \textbf{r}epair through exper\textbf{i}ence \textbf{a}ccumulation), which turns observed test-time repair trajectories, rather than isolated interactions, into reusable, failure-indexed, outcome-grounded, and selectively consolidated external evidence.
The initial generation serves as an information-gathering rollout: rather than guessing from the user query alone, diagnosis identifies the generator-specific failure, and sufficiently supported strategies are reused for later matching failures.
At inference, Memoria retains the initial video when no actionable failure or sufficiently supported match exists.

Formally, let $g$ be a frozen video generator mapping a prompt $\mathbf{p}$ and conditioning input $\mathbf{c}$ to a video $\mathbf{V}=g(\mathbf{c},\mathbf{p})$.
For each input $(\mathbf{c},\mathbf{p}_{\text{user}})$, an Initial Rewriter produces a generator-facing prompt $\mathbf{p}_0$ and initial video $\mathbf{V}_0=g(\mathbf{c},\mathbf{p}_0)$. After diagnosing $\mathbf{V}_0$, the Prompt Repairer is invoked for an actionable failure during exploration, but during inference only when that failure matches a deployed rule with evidence count at least $n_{\min}$. If it returns a repaired prompt $\mathbf{p}_1$, the system generates $\mathbf{V}_1=g(\mathbf{c},\mathbf{p}_1)$. Otherwise, it retains $\mathbf{V}_0$.
The memory $\mathcal{M}^{(g)}$ is built separately for each frozen generator $g$, then frozen and reused across deployment inputs to avoid repeated per-input search. We omit the superscript when clear.
The method is organized around three modules: Agentic Diagnosis grounds failures in tool-verified temporal windows, Comparative Experience Induction converts repaired trajectories into structured raw experiences, and Contradiction-Aware Consolidation promotes reliable staged experiences into rules in $\mathcal{M}$ (as shown in Figure~\ref{fig:pipeline}).
When generated during exploration, $\mathbf{V}_1$ is rediagnosed and compared with $\mathbf{V}_0$ to build memory. Appendix G provides the complete execution procedure.

\subsection{Diagnosing Failures with Temporally Localized Tools}
\label{sec:diagnosis}

\begin{figure}[h]
\centering
\includegraphics[width=0.75\columnwidth]{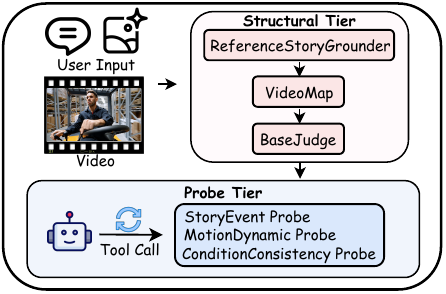}
\caption{\small\textbf{Agentic Diagnosis}. From the original user input, the current generator-facing prompt, and the generated video, a \emph{structural tier} derives the required event structure, a temporal video map, and coarse quality priors in a single pass. A \emph{probe tier} then adaptively invokes specialized probes on targeted temporal windows to verify suspected failures, yielding a temporally localized and evidence-grounded failure report.}
\label{fig:agentic}
\vspace{-1em}
\end{figure}

Cross-sample reuse requires recognizing underlying failures rather than query surfaces, whereas holistic VLM judgments provide phrasing-sensitive global impressions without localizing which segment failed or why.
We introduce \textbf{Agentic Diagnosis}, a temporally localized critique process (Figure~\ref{fig:agentic}) in which an LLM controller aligns required events from the original user intent to timestamps, then verifies each failure hypothesis in a targeted window with frame-level evidence.
Given $(\mathbf{c},\mathbf{p}_{\text{user}},\mathbf{p}_{\mathrm{cur}},\mathbf{V})$, where $\mathbf{p}_{\mathrm{cur}}$ is the prompt sent to the generator, it outputs a failure report $F$, actionable set $\mathcal{A}(F)$, and intent-preservation report.

\paragraph{Tool library.}
The one-pass structural tier begins with \textsc{ReferenceStoryGrounder}, which decomposes $\mathbf{p}_{\text{user}}$ into a required event graph $\mathcal{E}=\{(e_j, \tau_j)\}$ and, for I2V, parses the reference image into subject and object cards that specify what should be preserved.
The current generator-facing prompt ($\mathbf{p}_0$ or $\mathbf{p}_1$) explains the generator instruction but does not redefine required events.
\textsc{VideoMap} partitions the video into segments with per-segment captions and event alignments.
\textsc{BaseJudge} produces a coarse per-dimension score used as a prior for probe selection.
The probe tier verifies specific hypotheses in targeted windows: \textsc{Story-Event Probe} uses $\mathcal{E}$ to locate each event $e_j$'s expected window $\tau_j$, samples it densely, and returns an outcome from \{completed, partial, missing, wrong-event, uncertain\}, confidence, and localized evidence.
\textsc{Motion-Dynamic Probe} and \textsc{Condition-Consistency Probe} provide analogous checks. Fusion supplies the type-specific default severity listed in Appendix F when a probe omits it.

\paragraph{Controller and failure report.}
An LLM controller schedules tools through a ReAct~\cite{yao2022react} loop under the fixed call and frame budgets in Appendix F for all reported experiments.
A final judge fuses the structural scaffold and probe evidence into a failure report $F=\{(d_i, w_i, m_i, s_i, \rho_i, \epsilon_i)\}$, where $d_i$ is the affected quality dimension, $w_i$ the temporal window, $m_i$ the typed failure mode, $s_i\in[0,1]$ the normalized failure severity (larger is worse), $\rho_i\in[0,1]$ the confidence, and $\epsilon_i$ the supporting evidence.
It also compares the current generator-facing prompt with $\mathbf{p}_{\text{user}}$ in an intent-preservation report, treating removal of a difficult event as a mismatch rather than successful repair.
The actionable set $\mathcal{A}(F)$ contains temporally localized failures tied to a required event and satisfying $\rho_i s_i\geq\delta$. Completed, uncertain, and unlocalized findings do not trigger repair.
To compare $F_0$ and $F_1$, an LLM judge aligns diagnoses by event, dimension, and window, then assigns Positive, Negative, or Mixed using their failures, scores, evidence, and intent preservation under the fixed rubric and thresholds in Appendix F.

\subsection{Inducing Experience by Comparing Before-and-After Diagnoses}
\label{sec:induction}

Only the Prompt Repairer consumes cross-sample memory. Compact deployed rules are serialized directly into its context without a retriever.
Given $(\mathbf{c},\mathbf{p}_{\text{user}},\mathbf{p}_0,F_0,\mathcal{M})$, it produces a failure-conditioned prompt $\mathbf{p}_1$ when repair is activated. Each rule contains a condition schema, target failure mode, natural-language \texttt{do}/\texttt{avoid} direction, and evidence count drawn only from direction-consistent support. Opposing outcomes remain separate during contradiction resolution.
The consolidator LLM assigns confidence in $[0,1]$ from evidence strength, consistency, and specificity solely to break evidence-count ties, while $n_{\min}$ gates both promotion into $\mathcal{M}$ and inference activation.
Exploration may repair any actionable failure from the current diagnosis, consulting compatible deployed rules when available to avoid a cold-start deadlock. Inference repairs only with a condition-compatible deployed rule whose count reaches $n_{\min}$.
Multiple matches are prioritized by exact failure mode, then evidence count, then confidence. Positive experiences yield \texttt{rewrite\_strategy} rules whose \texttt{do} fields provide reusable directions. Negative experiences yield \texttt{risk\_pattern} rules whose \texttt{avoid} fields constrain repair during subsequent prompt generation. Compatible rules of both types may jointly condition the repair.

During exploration, \textbf{Comparative Experience Induction} maps each executed repair $(F_0,F_1,\mathbf{p}_0,\mathbf{p}_1)$ to a raw experience $e$ in $\mathcal{S}_{\mathrm{tmp}}$.
Because $\mathbf{V}_1$ alone cannot reveal changed dimensions, $e$ compares $F_0$ and $F_1$ to record dimension-resolved outcome evidence for the full trajectory.
Within each trace, $\mathbf{V}_0$ and $\mathbf{V}_1$ use the same seed and diagnostic pipeline configuration, reducing variation from independently sampled initial noise and improving comparability.
Because a rewrite may alter several prompt dimensions and the generator is stochastic, this comparison makes no causal claim about any individual $\mathbf{p}_0\!\rightarrow\!\mathbf{p}_1$ edit. Memoria records the composite repair action as observed evidence for later cross-sample consolidation rather than independent causal claims.

\paragraph{Three-way labeling.}
Each attempt is assigned a label $z\in\{\textit{Positive}, \textit{Negative}, \textit{Mixed}\}$.
It is \textit{Positive} when the targeted dimension improves without meaningful non-target degradation and the probes provide sufficient evidence.
It is \textit{Negative} when the rewrite clearly harms the target or introduces a reliable side effect that should be avoided.
It is \textit{Mixed} for non-deployable evidence, including trade-offs, unchanged or no-effect outcomes, conflicting probes, insufficient evidence, ambiguous localization, or unrelated visual changes.
Separating \textit{Mixed} from the two decisive labels is essential: it prevents uncertain evidence from being averaged into a deployable direction, while still retaining it as audit evidence for later consolidation and abstention decisions.

\paragraph{Structured entry.}
Each entry stores fixed fields --- \texttt{when} (the condition context), \texttt{failure\_mode} (the targeted defect), \texttt{avoid} and \texttt{do} (the composite phrasing direction to avoid or reuse), \texttt{type} (the label above), \texttt{repair\_observation} (the salient before--after visual change), and \texttt{reason} (a concise explanation of why this trajectory is relevant). Figure~\ref{fig:pipeline} illustrates one such entry.
The pair $\{\texttt{when},\texttt{failure\_mode}\}$ forms the explicit condition schema used for matching.
The fixed schema turns heterogeneous repair traces into field-aligned records that are directly comparable across samples, while grouping later by condition and repair direction rather than by surface wording lets consolidation merge paraphrased duplicates without treating free-form summaries as deployable memory.

\subsection{Contradiction-Aware Consolidation}
\label{sec:consolidation}

Raw experiences are too noisy and redundant for direct use: unchecked accumulation would inflate the LLM context and let stochastic artifacts from one video dominate future repairs~\cite{xiong2026memory}.
Memoria instead separates staging $\mathcal{S}_{\mathrm{tmp}}$ from deployed memory $\mathcal{M}$, which only the Prompt Repairer reads during subsequent inference. Consolidation returns updated $\mathcal{M}$ and a residual staging buffer.
Raw experiences enter $\mathcal{S}_{\mathrm{tmp}}$. Every $H$ exploration rollouts, consolidation promotes only directions whose evidence count reaches $n_{\min}$ and retains unresolved, uncertain, and under-threshold evidence there. Evidence absorbed or promoted is removed from active staging, while retained entries carry their existing counts forward, so each observation can increment a deployed rule at most once.
Contradiction rules operate within $\mathcal{S}_{\mathrm{tmp}}$ and at admission into $\mathcal{M}$ to prevent parallel conflicting repair directions.
Each raw or staged condition is represented as $q=(\texttt{when},\texttt{failure\_mode})$. For each pair, the LLM judges semantic similarity using only these fields and justifies it with their matched or conflicting values.

\paragraph{Direction-consistent merging.}
Condition-compatible Positive or Negative staged experiences with the same repair direction are merged by summing their evidence counts before promotion.
If the merged experience is compatible with an existing deployed rule, it is absorbed into that rule.
Rules with more supporting observations gain priority under the memory budget $N_{\text{max}}$, so that consistently supported repair strategies emerge from repeated evidence rather than from a single lucky attempt.

\paragraph{Opposing-direction resolution.}
When condition-similar evidence supports opposing directions, the consolidator does not average or retain them as parallel actionable rules.
If the condition fields distinguish subcases, it narrows \texttt{when}. Otherwise, higher evidence count wins, confidence breaks only a count tie, and an exact tie is \textit{Mixed}.
Losing or unresolved evidence remains staged, and any winning direction must still reach $n_{\min}$ before deployment.

\paragraph{Mixed-evidence quarantine.}
A \textit{Mixed} trajectory provides no deployable direction because of a trade-off, no observable effect, insufficient support, conflicting probes, or ambiguous localization.
It remains in $\mathcal{S}_{\mathrm{tmp}}$ as non-deployable audit evidence and is used to check newly arriving condition-similar experiences during future consolidation rounds.
It cannot remove an already deployed rule from $\mathcal{M}$.

Alongside these three cases, a narrowed subrule is deployable only after its subcase reaches $n_{\min}$ direction-consistent observations. Under-threshold subcases remain staged. The memory budget $N_{\text{max}}$ preserves diversity across failure modes while prioritizing deployed rules with larger evidence counts.
Each deployed rule keeps only the fields needed for failure-conditioned activation and auditability, including its condition schema, composite repair direction, outcome summary, type, evidence count, and confidence, and is invoked during subsequent inference through the LLM-based semantic rule matching described in Sec.~\ref{sec:induction}.

\begin{table*}[t]
\centering

\setlength{\tabcolsep}{7.5pt}
\renewcommand{\arraystretch}{0.8}
\begin{tabular}{l|cc|cc|cc|cc}
\toprule
\multirow{2}{*}{Method} & \multicolumn{2}{c|}{Attribute} & \multicolumn{2}{c|}{Object} & \multicolumn{2}{c|}{Background} & \multicolumn{2}{c}{Overall} \\
& TCR & TC-Score & TCR & TC-Score & TCR & TC-Score & TCR & TC-Score \\
\midrule
LTX-2.3 & 9.62 & 0.662 & 8.09 & 0.657 & 7.06 & 0.598 & 8.27 & 0.639 \\
SCMAPR & 28.46 & 0.813 & 34.47 & 0.809 & 29.80 & 0.745 & 30.80 & 0.789 \\
GenMAC & 41.92 & 0.827 & 18.72 & 0.760 & 45.10 & 0.816 & 35.73 & 0.802 \\
VISTA & \underline{47.31} & \underline{0.869} & \underline{38.30} & \underline{0.838} & \underline{48.24} & \underline{0.824} & \underline{44.80} & \underline{0.844} \\
\midrule
\textbf{Memoria} & \textbf{55.00} & \textbf{0.899} & \textbf{44.26} & \textbf{0.845} & \textbf{56.86} & \textbf{0.872} & \textbf{52.27} & \textbf{0.873} \\
\midrule
\textit{Improvement} & \textit{+16.3\%} & \textit{+3.4\%} & \textit{+15.6\%} & \textit{+0.8\%} & \textit{+17.9\%} & \textit{+5.9\%} & \textit{+16.7\%} & \textit{+3.4\%} \\
\bottomrule
\end{tabular}
\caption{Text-to-video results on TC-Bench. TCR is the percentage of videos satisfying all transition assertions. TC-Score is the mean assertion pass rate. Second-best results are underlined. The \textit{Improvement} row shows relative improvement over the second-best baseline (computed from unrounded values).}
\label{tab:t2v-results}
\end{table*}

\begin{table*}[t]
\centering
\setlength{\tabcolsep}{7.5pt}
\renewcommand{\arraystretch}{0.8}
\begin{tabular}{l|cc|cc|cc|cc}
\toprule
\multirow{2}{*}{Method} & \multicolumn{2}{c|}{Attribute} & \multicolumn{2}{c|}{Object} & \multicolumn{2}{c|}{Background} & \multicolumn{2}{c}{Overall} \\
& TCR & TC-Score & TCR & TC-Score & TCR & TC-Score & TCR & TC-Score \\
\midrule
LTX-2.3 & 13.93 & 0.639 & 1.30 & 0.535 & 12.22 & 0.584 & 8.83 & 0.591 \\
SCMAPR & \underline{26.79} & 0.703 & 6.09 & 0.588 & \underline{16.67} & \underline{0.629} & \underline{17.33} & 0.648 \\
GenMAC & 22.50 & 0.688 & 3.04 & 0.558 & 7.78 & 0.552 & 12.83 & 0.617 \\
VISTA & 24.64 & \underline{0.721} & \underline{6.52} & \underline{0.604} & 13.33 & 0.621 & 16.00 & \underline{0.661} \\
\midrule
\textbf{Memoria} & \textbf{33.93} & \textbf{0.750} & \textbf{8.70} & \textbf{0.662} & \textbf{17.78} & \textbf{0.708} & \textbf{21.83} & \textbf{0.710} \\
\midrule
\textit{Improvement} & \textit{+26.7\%} & \textit{+4.0\%} & \textit{+33.3\%} & \textit{+9.5\%} & \textit{+6.7\%} & \textit{+12.5\%} & \textit{+26.0\%} & \textit{+7.4\%} \\
\bottomrule
\end{tabular}
\caption{Image-to-video results on TC-Bench. TC-Score follows the official assertion--frame-consistency metric. Second-best results are underlined. The \textit{Improvement} row shows relative improvement over the second-best baseline (computed from unrounded values).}
\label{tab:i2v-results}
\vspace{-1em}
\end{table*}

\section{Experiments}

We evaluate Memoria on TC-Bench and StoryEval by addressing four research questions (RQs):
\begin{itemize}[leftmargin=*]
  \setlength{\itemsep}{0pt}\setlength{\topsep}{1pt}\setlength{\parsep}{1pt}
  \item \textbf{RQ1:} Does cross-sample reuse of repair experience improve compositional instruction following over memory-free baselines?
  \item \textbf{RQ2:} Does Memoria improve compositional instruction following without substantially compromising perceptual video quality?
  \item \textbf{RQ3:} How does each component contribute to Memoria's performance?
  \item \textbf{RQ4:} How efficiently does Agentic Diagnosis allocate frames, and how does held-out performance evolve as exploration increases?
\end{itemize}

\begin{table*}[t]
\centering

{
\setlength{\tabcolsep}{5pt}
\begin{tabular}{llcccccccc}
\toprule
Setting & Method & VI-Bg & VI-Subj & Background & Subject & Aesthetic & ImageQuality & Dynamic & Motion \\
\midrule
T2V & LTX-2.3 & -- & -- & 0.920 & 0.857 & \textbf{0.558} & 0.620 & 0.406 & \textbf{0.989} \\
T2V & \textbf{Memoria} & -- & -- & \textbf{0.938} & \textbf{0.914} & 0.553 & \textbf{0.664} & \textbf{0.566} & 0.985 \\
\midrule
I2V & LTX-2.3 & 0.954 & 0.943 & 0.910 & 0.870 & \textbf{0.530} & \textbf{0.637} & 0.500 & 0.989 \\
I2V & \textbf{Memoria} & \textbf{0.968} & \textbf{0.964} & \textbf{0.919} & \textbf{0.900} & 0.513 & \textbf{0.637} & \textbf{0.525} & \textbf{0.990} \\
\bottomrule
\end{tabular}
}
\caption{Visual quality metrics of VBench/VBench-I2V~\cite{huang2024vbench,huang2025vbench++} on TC-Bench T2V and I2V prompts.}
\label{tab:vbench-i2v}
\end{table*}

\subsection{Experimental Setup}

\paragraph{Benchmarks and metrics.}
We use TC-Bench~\citep{feng2024tc}, which evaluates whether generators complete compositional state transitions across three dimensions: Attribute (e.g., color, size), Object (e.g., appearance, disappearance), and Background (e.g., weather, lighting).
It reports two metrics per dimension: Transition Completion Ratio (TCR, \%), the percentage of videos satisfying all transition assertions, and TC-Score ($[0,1]$), which uses assertion pass rate for T2V and the official assertion--frame-consistency score for I2V (Appendix D).
We evaluate on both T2V and I2V settings, and additionally report VBench~\citep{huang2024vbench} to verify visual quality. We also evaluate T2V on StoryEval~\citep{wang2024storyeval}, counting an event as complete only when three independent strict-mode judgements unanimously pass it. Appendix D details the protocol and aggregation.

\paragraph{Exploration and test split.}
The T2V and I2V exploration prompts are drawn from VidProM~\citep{wang2024vidprom} and TIP-I2V~\citep{wang2025tip}, respectively. Memoria then freezes $\mathcal{M}$ and, without any further memory updates, evaluates on the disjoint full TC-Bench test sets. The frozen T2V memory is additionally evaluated on the disjoint full StoryEval set. Appendix G details the exploration scale, quality filtering, and fixed splits.
Each raw experience contributes one observation to the staged evidence count.
  
\paragraph{Baselines and implementation.}
We compare LTX-2.3 with three prompt-refinement baselines: SCMAPR~\citep{yang2026scmapr}, GenMAC~\citep{huang2026genmac}, and VISTA~\citep{long2026vista}.
All baselines reset their state for each input.
Within each backbone comparison, all methods use the same frozen generator and generation configuration. Appendix B provides the exact settings.
We use Gemini-3.1-pro-preview as the LLM controller for all modules. The vision tool library uses CLIP for appearance matching and optical flow for motion.
For both T2V and I2V, we use the fast diagnostic budget and fix $\delta=0.25$, $n_{\min}=G+1=5$, and $N_{\text{max}}=32$ rules. Each exploration batch contains $H=64$ rollouts, after which the staging buffer is consolidated. Since each rollout contributes at most one observation to a given rule, one prompt's $G=4$ rollouts cannot alone deploy it. The same $n_{\min}$ gates promotion and inference activation.

\subsection{Main Results}

Tables~\ref{tab:t2v-results} and~\ref{tab:i2v-results} summarize the TC-Bench results. For T2V, Memoria outperforms memory-free baselines across all transition categories and metrics, supporting the benefit of accumulated experience for recurring failures.
On HunyuanVideo-1.5, Memoria improves overall TCR over VISTA by 13.07 percentage points (36.93 vs.~23.87), supporting generalization beyond one video backbone (Appendix C).
Under image conditioning, Memoria achieves the best overall TCR and TC-Score and leads all reported category-level metrics, showing that failure-conditioned repair memory also benefits the more constrained I2V setting.
On StoryEval (Table~\ref{tab:storyeval-results}), Memoria ranks first in every reported category and raises the overall completion rate from VISTA's 66.3 to 69.6. Its larger gains on Human, Object, and Creative prompts further support transfer beyond TC-Bench state transitions to diverse multi-event narratives.
Table~\ref{tab:vbench-i2v} further shows that Memoria remains comparable to the underlying generator in perceptual quality while improving reference consistency, subject/background alignment, and dynamics.
Qualitative comparisons in Appendix A further illustrate that Memoria completes ordered multi-event sequences that VISTA misses despite its repeated per-input search.

\begin{table}[h]
\centering
\setlength{\tabcolsep}{0.9pt}
\renewcommand{\arraystretch}{0.9}
\begin{tabular}{lcccccc}
\toprule
Method & Human & Animal & Object & Creative & Retrieval & Avg. \\
\midrule
LTX-2.3 & 37.4 & 33.0 & 26.7 & 21.3 & 45.2 & 32.4 \\
SCMAPR & 62.7 & 56.3 & 50.2 & 47.3 & 65.3 & 56.4 \\
GenMAC & 50.6 & 48.6 & 42.8 & 34.8 & 57.6 & 48.4 \\
VISTA & \underline{65.0} & \underline{69.7} & \underline{61.0}  & \underline{55.5} & \underline{72.1} & \underline{66.3} \\
\midrule
\textbf{Memoria} & \textbf{73.8} & \textbf{71.7} & \textbf{65.1} & \textbf{61.8} & \textbf{72.7} & \textbf{69.6} \\
\midrule
\textit{Improve.} & \textit{+13.5\%} & \textit{+2.8\%} & \textit{+6.8\%} & \textit{+11.3\%} & \textit{+0.8\%} & \textit{+5.0\%} \\
\bottomrule
\end{tabular}
\caption{StoryEval results on multi-event T2V generation. Event-level story-completion rates are reported in percentage points. Avg. is computed over the full benchmark. The \textit{Improve.} row shows relative improvement over the second-best baseline (computed from unrounded values).}
\label{tab:storyeval-results}
\vspace{-0.5em}
\end{table}

\subsection{Ablation Study}

Table~\ref{tab:ablation} groups the variants into core pipeline ablations, memory-compression controls, and prompt-rewriting controls. The core group tests the sources of reusable repair evidence. \textit{w/o Agentic Diagnosis} replaces tool-grounded diagnosis with a matched-budget holistic VLM judgment, while \textit{w/o Comparative Experience Induction} replaces the fixed experience schema with free-form summaries. \textit{w/o Repair Memory} removes exploration, induction, consolidation, and memory-based activation. It retains Initial Rewriting and Agentic Diagnosis, then performs at most one repair for an actionable initial failure using only $(\mathbf{c},\mathbf{p}_{\text{user}},\mathbf{p}_0,F_0)$ without memory rules. Their consistent drops show that structured trajectory comparison, and cross-sample retention provide complementary benefits across distinct failure conditions. Two controlled variants then decompose memory compression. \textit{No Contradiction Handling} uses count-only consolidation while keeping the remaining pipeline unchanged. \textit{Shuffled Memory} preserves memory size, entry format, and inference protocol but randomly permutes condition--direction pairings. Their respective results show that conflict resolution and condition-aligned repair knowledge are both important. Finally, \textit{w/o Initial Rewriter} feeds $\mathbf{p}_{\text{user}}$ directly to the generator, whereas \textit{Only Initial Rewriter} directly returns $\mathbf{V}_0$ generated from $\mathbf{p}_0$ without diagnosis or repair. These controls show that direct LLM rewriting alone cannot account for the full-system gains.

\begin{table}[h]
\centering

\setlength{\tabcolsep}{11pt}
\renewcommand{\arraystretch}{0.9}
\begin{tabular}{lcc}
\toprule
\multirow{2}{*}{Variant} & \multicolumn{2}{c}{Overall} \\
& TCR & TC-Score \\
\midrule
Full Memoria & \textbf{52.27} & \textbf{0.873} \\
\midrule
w/o Agentic Diagnosis & 44.93 & 0.845 \\
w/o Experience Induction & 45.60 & 0.853 \\
w/o Repair Memory & 31.47 & 0.779 \\
\midrule
No Contradiction Handling & 42.67 & 0.845 \\
Shuffled Memory & 28.93 & 0.766 \\
\midrule
w/o Initial Rewriter & 15.20 & 0.682 \\
Only Initial Rewriter & 31.47 & 0.769 \\
\bottomrule
\end{tabular}
\caption{Ablation study on TC-Bench T2V. Rows are grouped into core pipeline ablations, memory-consolidation controls, and prompt-rewriting controls.}
\label{tab:ablation}
\end{table}

\subsection{Diagnostic Efficiency and Exploration Scaling}

\begin{figure}[h]
\centering
\includegraphics[width=0.96\columnwidth]{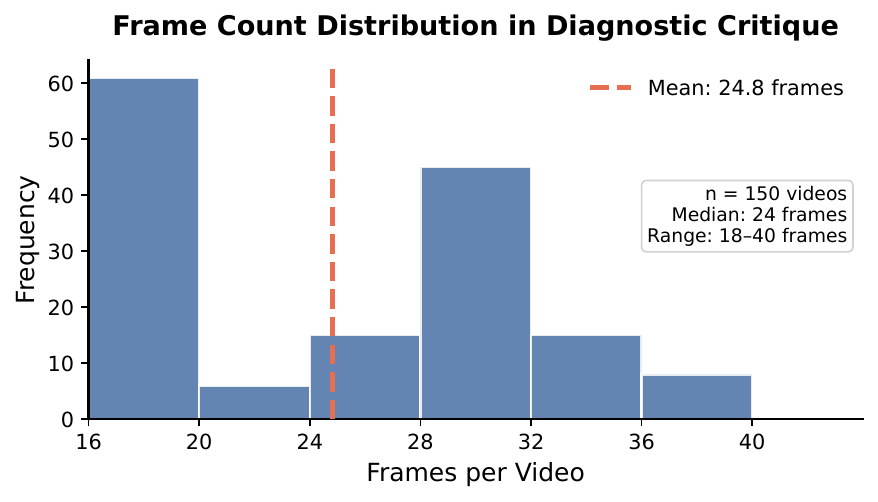}
\vspace{-0.5em}
\caption{Distribution of frames sampled per video during Agentic Diagnosis across 150 T2V samples. The structural tier provides a fixed scaffold, while probe-tier tools adaptively add frames only for targeted failure verification.}
\label{fig:frame-distribution}
\vspace{-1em}
\end{figure}

\paragraph{Diagnostic frame budget.}
Figure~\ref{fig:frame-distribution} shows that Agentic Diagnosis keeps a bounded frame budget while allocating extra probes only when the controller detects hypotheses that require verification. Compared with the matched-budget holistic VLM ablation, this supports the design choice of spending frames on targeted temporal windows rather than uniformly sampling the whole video. Appendix A provides a qualitative example in which localized probing reveals a rapid transition failure missed by holistic sampling.

\begin{figure}[h]
\centering
\includegraphics[width=\columnwidth]{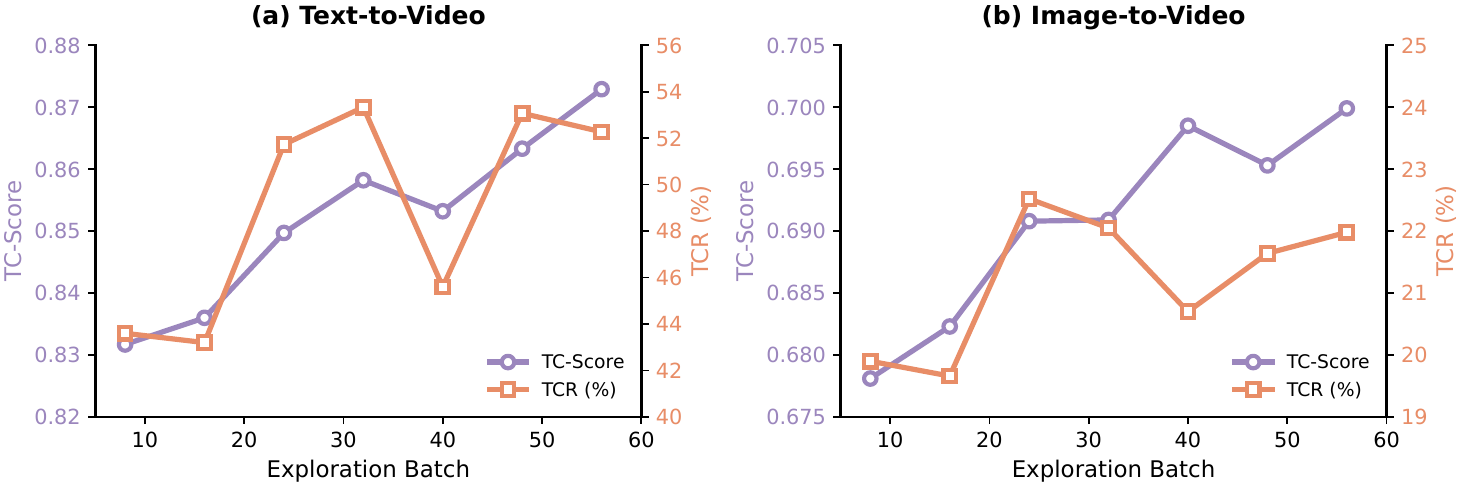}
\caption{Test-set performance as exploration accumulates on TC-Bench. Each batch contains 64 rollouts from 16 distinct prompts ($G=4$).}
\label{fig:exploration-scaling}
\vspace{-1em}
\end{figure}

\paragraph{Exploration budget and test performance.}
Figure~\ref{fig:exploration-scaling} tracks held-out performance as exploration accumulates more repair experience. Both T2V and I2V exhibit an overall upward trend despite local fluctuations, with early gains reflecting broadly useful rules and later gains reflecting less frequent conditions. Since memory is applied to unseen test prompts, this trend supports cross-sample transfer rather than a per-sample budget effect.

\section{Conclusion}

We presented Memoria, a memory-augmented framework for compositional video generation that turns isolated test-time prompt repairs into failure-indexed, outcome-grounded memory for future inputs. Its temporally localized diagnosis, experience induction, and contradiction-aware consolidation promote only sufficiently supported rules while withholding uncertain or conflicting evidence. Experiments show improved temporal composition generation, demonstrating transfer across similar failures under a frozen generator.

\section*{Acknowledgments}
This work is supported by the Guangdong Basic and Applied Basic Research Foundation (Grant No. 2025A1515010247), the CCF-Kuaishou Large Model Explorer Fund (NO.CCF-KuaiShou 2025004), the National Natural Science Foundation of China (Grant No. 62506133) and the Fundamental Research Funds for the Central Universities (Grant No. 2026ZYGXZR011).

\bibliography{aaai2027}

\appendix

\section{Qualitative Case Analyses}

\subsection{Localized Diagnosis of a Rapid Transition}

\begin{figure*}[t]
\centering
\includegraphics[width=0.95\textwidth]{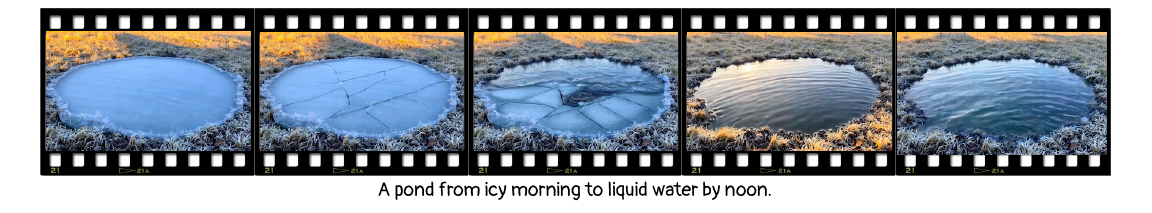}
\caption{Case analysis of Agentic Diagnosis. A holistic VLM diagnosis with 25 uniformly sampled frames overlooks the brief, physically implausible emergence of water. Agentic Diagnosis marks the transition as uncertain during its structural pass, samples the suspicious temporal window more densely with a localized probe, and identifies the failed transition.}
\label{fig:case-diagnosis}
\end{figure*}

Figure~\ref{fig:case-diagnosis} presents a representative example for the prompt \textit{``A pond from icy morning to liquid water by noon.''} The video initially develops plausible cracks across the frozen pond, but liquid water then appears abruptly and spreads over the snow-covered surface without a physically coherent melting process. Although the initial and final states roughly match the requested transition, the transition process itself should be judged as failed.

The holistic 25-frame VLM diagnosis does not flag this error because the abnormal transition occurs within a brief interval: uniform sampling emphasizes the plausible endpoints but may not provide enough intermediate evidence to reveal the discontinuity. In contrast, Agentic Diagnosis first identifies the rapid change as uncertain from the structural scaffold, then allocates additional frames to the target window. The localized evidence exposes the abrupt appearance of water, allowing the final judge to diagnose a process-level failure that holistic sampling misses.

\subsection{Comparison with VISTA}

\begin{figure*}[t]
\centering
\includegraphics[width=0.98\textwidth]{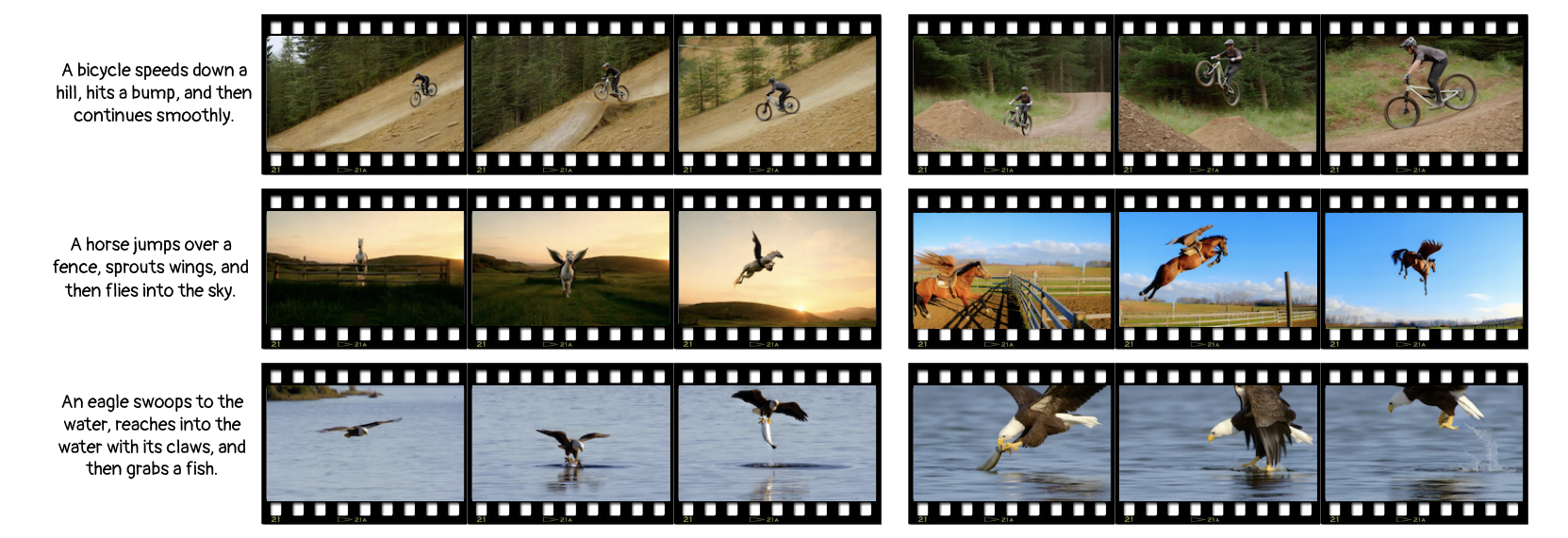}
\caption{Qualitative comparison between Memoria (left) and VISTA (right). Rows correspond to the bicycle, horse, and eagle prompts, respectively. Memoria completes each requested event in a clear temporal order: accelerating downhill, crossing a bump, and continuing smoothly; jumping over a fence before sprouting wings and flying; and swooping to the water before grabbing and carrying away a fish. VISTA misses the initial descent, introduces the horse's wings prematurely, and fails to retrieve the fish, respectively.}
\label{fig:case-vista}
\end{figure*}

Figure~\ref{fig:case-vista} compares Memoria with VISTA on three multi-event prompts: (i) \textit{``A bicycle speeds down a hill, hits a bump, and then continues smoothly''}; (ii) \textit{``A horse jumps over a fence, sprouts wings, and then flies into the sky''}; and (iii) \textit{``An eagle swoops to the water, reaches into the water with its claws, and then grabs a fish.''} In the bicycle case, Memoria depicts downhill acceleration, a visible bump, and smooth continued descent, whereas VISTA does not establish the requested downhill motion from the outset. In the horse case, Memoria keeps the horse wingless while it clears the fence, then shows it sprouting wings and flying upward; VISTA begins with an already winged horse and therefore misses the transformation event. In the eagle case, Memoria shows the eagle swooping from above, retrieving a fish from the water, and carrying it away, while VISTA starts near the surface and pushes the fish into the water rather than grabbing it.

These cases illustrate that repeated per-input generation and selection do not by themselves guarantee ordered event completion. By consolidating successful repairs across exploration samples, Memoria transfers reusable guidance to unseen prompts and produces coherent event sequences without VISTA's repeated video generations at inference. Together with the quantitative results, the examples support the value of amortizing prior repair experience rather than restarting high-cost search for every input.

\section{Inference Compute and Baseline Implementation Details}

We report per-input inference cost before the common TC-Bench evaluation using video-model calls, LLM/VLM calls, and configured completion-token budgets under each method's reported call schedule. SCMAPR's entry is estimated from its saved outputs using the standard four-characters-per-token conversion.

For all LTX-2.3 comparisons, every method uses the same frozen generator and generation settings: 10-second videos at 480p and 24 fps with 30 sampling steps.

\paragraph{Computing infrastructure.}
All experiments were run on 16 GPUs with 80 GB memory each and Intel(R) Xeon(R) Platinum 8468 CPUs (x86\_64), under Ubuntu 22.04.5 LTS.

\begin{table}[t]
\centering
\caption{Per-test-input inference compute under the reported call schedules. Memoria values use the empirical mean probe count from the diagnostic logs.}
\label{tab:inference-cost}
\setlength{\tabcolsep}{3pt}
\resizebox{\columnwidth}{!}{
\begin{tabular}{lccc}
\toprule
Method & Video-model calls & LLM/VLM calls & Completion-token budget \\
\midrule
SCMAPR & 1 & 3 & $\approx$0.34K \\
GenMAC & 2 & 5 & $\approx$10K \\
VISTA (T2V/I2V) & 10 & 13/14 & $\approx$23.6K/24.1K \\
Memoria (retain/repair) & 1/2 & 11.32/12.32 & $\approx$19.3K/20.0K \\
\bottomrule
\end{tabular}
}
\end{table}

\paragraph{Call schedules.}
SCMAPR invokes its scenario classifier, policy generator, and prompt refiner before one video generation. GenMAC generates an initial layout and video, then invokes verification and three suggestion/correction calls before generating the second video. VISTA generates six initial and four improved videos; its tournaments, critique, and rewriting require 13 T2V calls, plus one image-description call for I2V. Memoria uses one Initial-Rewriter call and one diagnosis. A diagnosis with $q$ probes contains $q+4$ planner calls and $q+4$ tool/final-judge calls, with 768-token rewrite/repair caps, 1,536-token planner caps, and 1,536--2,048-token diagnostic caps. In the 150-sample T2V, 61 cases (40.7\%) use no localized probe; $q$ has mean 1.16 and range 0--3. This empirical mean yields the Memoria entries in Table~\ref{tab:inference-cost}; the fast-budget bound $B(E)=6$ gives worst-case ceilings of 36.6K/37.4K tokens.

Under this empirical T2V accounting, even Memoria's repair path uses fewer video-model calls (2 vs.~10), LLM/VLM calls (12.32 vs.~13), and completion-token allowance (20.0K vs.~23.6K) than VISTA, the strongest evaluated baseline.

\paragraph{One-time exploration and deployment efficiency.}
Memoria builds each modality-specific memory through a one-time exploration of only 896 prompts. Once constructed, the memory is frozen and reused across disjoint deployment inputs without further exploration or updates, avoiding repeated multi-generation search for every request. As Table~\ref{tab:inference-cost} shows, Memoria uses only one video-model call when retaining the initial output and two when repairing, compared with 10 calls for VISTA. This distinction is important for production-scale systems because offline development is incurred once, whereas inference cost recurs for every served request and accumulates with deployment traffic. Reducing repeated video generations directly lowers recurring accelerator usage, latency, and serving cost. Memoria therefore trades a limited one-time exploration stage for sustained per-input savings whose benefit grows as the same memory serves more inputs.

\section{Backbone Generalization on HunyuanVideo-1.5}
\label{app:backbone-generalization}

To verify that the framework applies beyond one video backbone, we repeat the TC-Bench T2V evaluation with HunyuanVideo-1.5. We reuse the exploration prompts but rebuild $\mathcal{M}^{(g)}$ from HunyuanVideo-1.5 rollouts; no LTX-derived memory is reused. Table~\ref{tab:hunyuan-t2v} shows consistent gains across all categories.

\begin{table*}[t]
\centering
\caption{TC-Bench T2V results when the frozen video generator is replaced with HunyuanVideo-1.5. TCR is reported in percentage points; TC-Score is on $[0,1]$.}
\label{tab:hunyuan-t2v}
\renewcommand{\arraystretch}{0.8}
\setlength{\tabcolsep}{5pt}
\resizebox{0.85\textwidth}{!}{
\begin{tabular}{l|cc|cc|cc|cc}
\toprule
\multirow{2}{*}{Method} & \multicolumn{2}{c|}{Attribute} & \multicolumn{2}{c|}{Object} & \multicolumn{2}{c|}{Background} & \multicolumn{2}{c}{Overall} \\
& TCR & TC-Score & TCR & TC-Score & TCR & TC-Score & TCR & TC-Score \\
\midrule
HunyuanVideo-1.5 & 15.00 & 0.633 & 8.51 & 0.640 & 3.92 & 0.531 & 9.20 & 0.601 \\
VISTA & 22.69 & 0.784 & 26.81 & \textbf{0.750} & 22.35 & 0.713 & 23.87 & 0.749 \\
\textbf{Memoria} & \textbf{44.62} & \textbf{0.835} & \textbf{28.51} & \textbf{0.750} & \textbf{36.86} & \textbf{0.761} & \textbf{36.93} & \textbf{0.783} \\
\bottomrule
\end{tabular}
}
\end{table*}

\section{Reliability of the Automatic Evaluator}
\label{app:eval-consistency}

TC-Bench evaluates temporal compositionality with frame-indexed VLM assertions covering transition completion, transition consistency, and other objects. TCR counts a sample as completed only when all transition-completion and transition-consistency assertions pass. For T2V, TC-Score is the mean assertion pass rate. For I2V, we follow the official definition $\mathrm{TC}=\frac{2}{3}S_{\mathrm{assert}}+\frac{1}{3}\phi(S_{\mathrm{clip}})$, where $S_{\mathrm{assert}}$ averages non-consistency assertions and $S_{\mathrm{clip}}$ is the mean consecutive-frame similarity from 16 uniformly sampled frames using CLIP ViT-L/14@336px. The mapping $\phi$ is 0 below 0.90, 1 above 0.98, and linear in between.

\paragraph{Protocol.}
We evaluate TC-Bench outputs with GPT-5.4 as the VLM judge. Each prompt--video sample is scored five independent times, and the per-sample TCR and TC-Score are averaged before category aggregation.

\paragraph{StoryEval strict protocol.}
For StoryEval, we follow the official event-level verification protocol with GPT-5.4 as the VLM judge. Each specified event is judged independently three times in strict mode and counts as completed only when all three votes are positive; otherwise, it is marked incomplete. A prompt's completion rate is the mean of these unanimous event labels, and category and overall scores aggregate the full test set. This conservative rule reduces false positives from evaluator stochasticity by requiring consistent evidence across repeated judgements.

\paragraph{Five-run aggregation.}
Table~\ref{tab:eval-consistency} summarises the evaluation protocol used for the automatic metrics. Averaging five independent GPT-5.4 evaluations over available test outputs makes the category-level numbers less sensitive to borderline assertions, such as partial color changes or object appearances near a frame boundary. We apply the same aggregation to both TCR and TC-Score.

\begin{table}[t]
\centering
\caption{Five-run GPT-5.4 evaluation protocol for automatic TC-Bench scoring.}
\label{tab:eval-consistency}
\renewcommand{\arraystretch}{1.15}
\setlength{\tabcolsep}{6pt}
\resizebox{0.92\columnwidth}{!}{
\begin{tabular}{|l|c|}
\hline
\rowcolor{gray!15}
\textbf{Statistic} & \textbf{Value} \\
\hline
Evaluator passes per sample        & 5 \\
\hline
\rowcolor{gray!8}
VLM judge                          & GPT-5.4 \\
\rowcolor{gray!8}
Reported TCR                       & Five-run per-sample average \\
\rowcolor{gray!8}
Reported TC-Score                  & Five-run per-sample average \\
\hline
\end{tabular}
}
\end{table}

\paragraph{Human--automatic correlation.}
On the same 120-prompt subset used below, three annotators independently provide per-video binary transition-completion labels for Memoria and every baseline, following the completion protocol used to derive TCR. These labels, averaged across annotators for each prompt--method pair, are used only for the human--automatic correlation and are distinct from the pairwise preference labels below. Pearson correlation is $r=95.1\%$ and Spearman correlation is $\rho=93.4\%$, indicating that TCR tracks human completion judgements on this subset. TC-Score remains complementary partial-credit evidence for transitions that are progressing but not fully completed.

\section{Human Evaluation}
\label{app:human-eval}

We complement the automatic metrics with a blind pairwise study that compares Memoria against VISTA, the strongest non-Memoria baseline on TC-Bench.

\paragraph{Protocol.}
For this study, we reuse the same 120 prompts (80\% of the 150-prompt TC-Bench T2V test set), stratified by transition category (40 Attribute, 40 Object, 40 Background), but collect a separate set of pairwise labels only for Memoria and VISTA. For every prompt, three annotators independently view the two systems' videos in randomized left/right order and rate three dimensions: (i) \emph{event completion} --- whether the specified transition is fully realized; (ii) \emph{visual quality} --- perceptual fidelity, motion plausibility, and temporal coherence; and (iii) \emph{overall} preference. Each dimension allows three choices: Memoria, VISTA, or Tie. Annotators are volunteer researchers experienced in video generation, participate without compensation, and are blind to system identity.

\begin{table}[t]
\centering
\caption{Blind pairwise human preferences on 120 TC-Bench T2V prompts. Each row descriptively aggregates 360 votes; the sum is 100\%.}
\label{tab:human-eval}
\renewcommand{\arraystretch}{1.15}
\setlength{\tabcolsep}{4.5pt}
\resizebox{\columnwidth}{!}{
\begin{tabular}{|l|c|c|c|}
\hline
\rowcolor{gray!15}
\textbf{Dimension} & \textbf{Memoria (\%)} & \textbf{VISTA (\%)} & \textbf{Tie (\%)} \\
\hline
Event Completion  & \textbf{57.8} & 25.6 & 16.6 \\
Visual Quality    & \textbf{40.8} & 31.4 & 27.8 \\
\hline
\rowcolor{gray!8}
Overall           & \textbf{54.7} & 28.1 & 17.2 \\
\hline
\end{tabular}
}
\end{table}

\paragraph{Results.}
Table~\ref{tab:human-eval} reports descriptive vote shares. Memoria leads VISTA on Event Completion (57.8\% vs.\ 25.6\%) and Overall preference (54.7\% vs.\ 28.1\%); Visual Quality is closer (40.8\% vs.\ 31.4\%, with 27.8\% ties). Fleiss' $\kappa$ is 0.57, 0.48, and 0.53 for Event Completion, Visual Quality, and Overall, respectively. We treat prompts, rather than their three correlated votes, as the sampling units. The descriptive preferences align with the automatic T2V results.

\section{Tool Implementation Details}

This appendix documents the technical implementation of the critique tools used in the Memoria diagnostic pipeline.

\subsection{Structural Tier: Event Graph Construction}

\paragraph{ReferenceStoryGrounder.}
Decomposes the prompt into ordered events and, for I2V, extracts visual anchors from the reference image using Gemini-3.1-pro-preview with structured JSON output.

\paragraph{VideoMap.}
Produces time-localized video understanding by segmenting the video into temporal windows with captions and candidate event assignments. Samples sparse frames (1 fps, up to 10 frames) across the full duration. Using Gemini-3.1-pro-preview, it generates segments (one per requested event, bounded between 1 and 5) with: (1) \texttt{id} (S1, S2, ...), (2) \texttt{time\_window} in seconds, (3) \texttt{caption} (concrete visual description), and (4) \texttt{candidate\_events} (which story events from the event graph might occur in this segment).

\subsection{Assessment Tier: Initial Scoring}

\paragraph{BaseJudge.}
Assigns coarse-grained scores before probe-based diagnosis. Uniformly samples 5 frames from the 10-second video. For I2V, evaluates three dimensions: (1) \texttt{reference\_grounding} (preservation of reference image subject identity, attributes, objects, background, style), (2) \texttt{story\_execution} (whether requested events happen in correct order with visible end states), and (3) \texttt{motion\_dynamics} (sufficient, directionally correct, physically plausible motion). For T2V, omits reference\_grounding. Uses a fixed rubric with score anchors: 1.0 (clearly satisfies), 0.7 (mostly satisfies with minor issues), 0.4 (weak or partial), 0.1 (mostly absent). Also produces \texttt{failure\_candidates}: hypothesized failures with type, target, time window, evidence, confidence, and severity. Returns rationale per dimension and uncertainty about what sparse frames cannot prove.

\subsection{Diagnosis Tier: Targeted Probes}

\paragraph{Story-Event Probe.}
Verifies event completion within a specific time window. Accepts: video path, event object (id + content), time window, sampling fps (default 2), and max\_frames (default 10). Uses adaptive frame sampling via \texttt{read\_sampled\_frames}: uniformly samples timestamps at the given fps within the window, then caps at max\_frames by uniform subsampling if needed. Gemini-3.1-pro-preview inspects sampled frames and returns: (1) \texttt{result} $\in$ \{\texttt{completed}, \texttt{partial}, \texttt{missing}, \texttt{wrong\_event}, \texttt{uncertain}\}, (2) \texttt{event\_completion\_score} $\in [0,1]$, (3) \texttt{evidence} (one-sentence frame/time citation), and (4) \texttt{confidence} $\in [0,1]$.

\paragraph{Motion-Dynamic Probe.}
Assesses motion sufficiency and action correctness in a local window. Samples frames at specified fps (default 2, max 12 frames). Computes three metrics: (1) \texttt{dynamic\_degree}: uses VBench RAFT-based optical flow for motion magnitude; (2) \texttt{motion\_smoothness}: VBench AMT-S metric for temporal coherence; (3) \texttt{action\_correctness}: Gemini-3.1-pro-preview visually judges whether the requested action occurs with correct direction and semantics, using RAFT evidence as supporting context. Returns diagnosis list if: dynamic\_degree $<$ 0.12 (weak\_motion), or VLM detects wrong\_motion\_direction / unnatural\_motion. Each diagnosis includes failure\_type, target, evidence, and confidence.

\paragraph{Condition-Consistency Probe (I2V).}
Detects reference drift by comparing the conditioning image $\mathbf{c}$ directly with video frames sampled from a local target window at the specified fps (default 1, max 6 frames). Computes: (1) local color histogram similarity using OpenCV 8$\times$8$\times$8 RGB histograms with correlation metric; (2) VBench metrics: \texttt{video\_image\_subject\_consistency} (DINO ViT-B/16), \texttt{video\_image\_background\_consistency} (DreamSim), \texttt{temporal\_subject\_consistency} (DINO ViT-B/16), \texttt{temporal\_background\_consistency} (CLIP ViT-B/32); (3) Gemini-3.1-pro-preview visual comparison producing \texttt{reference\_match\_score}, \texttt{attribute\_match\_score}, \texttt{background\_match\_score}, evidence, and diagnosis. Returns \texttt{drift\_detected} if minimum consistency score $<$ 0.45 or VLM confirms drift; otherwise \texttt{consistent}.

\subsection{Controller Budget and Stopping}

Reported T2V and I2V runs use the same fast policy. For $E$ required events, the three structural tools run once each and do not consume the shared probe budget of $B(E)=\max(6,E+4)$ calls and $\max(40,10E+16)$ frames. Story, motion, and consistency probes have per-call caps of 10, 12, and 6 frames, respectively; calls are allocated adaptively across applicable probe types, and an identical probe--event--window call cannot repeat. T2V uses the story and motion probes, while I2V additionally uses the condition-consistency probe. The planner stops when evidence is sufficient or further probes are unlikely to change the judgement; exhausted budgets reject further probes and invoke the final judge on accumulated evidence. A 64-step ReAct cap is a safety backstop.

\subsection{Failure Normalization and Before--After Comparison}
\label{app:failure-comparison}

Fusion clips confidence $\rho$ and severity $s$ to $[0,1]$. Missing severity defaults to 0.90 for \texttt{missing\_event}; 0.85 for \texttt{weak\_motion}, \texttt{wrong\_motion}, \texttt{wrong\_motion\_direction}, and \texttt{subject\_identity\_drift}; 0.80 for \texttt{wrong\_event}, \texttt{wrong\_order}, \texttt{attribute\_drift}, \texttt{object\_missing}, and \texttt{scene\_melting}; 0.75 for \texttt{unnatural\_motion} and \texttt{background\_drift}; 0.70 for \texttt{partial\_event} and \texttt{temporal\_flicker}; and 0.65 for an unrecognized type. Completed and uncertain outcomes are not failures. Fusion retains failures with $\rho s\geq\delta$ ($\delta=0.25$ in all experiments). The LLM comparative judge labels an aligned before--after pair \textit{Positive} when the target improves without reliable non-target degradation or intent loss, \textit{Negative} when the target worsens, a reliable non-target degradation appears, or intent is lost, and \textit{Mixed} for unchanged, conflicting, insufficient, or trade-off evidence.

\subsection{Frame Sampling Strategy}

All probes share a common frame sampling routine: given video path, time window $[t_{\text{start}}, t_{\text{end}}]$, sampling fps $f_s$, and max\_frames $N_{\text{max}}$, it: (1) generates candidate timestamps $t = t_{\text{start}} + k/f_s$ for $k = 0, 1, 2, \ldots$ until $t > t_{\text{end}}$; (2) if candidate count exceeds $N_{\text{max}}$, uniformly subsamples $N_{\text{max}}$ timestamps via linear index mapping; (3) converts timestamps to frame indices using native video fps; (4) sequentially reads video with OpenCV, extracting frames at target indices. This ensures budget-constrained, temporally uniform sampling within any specified window.

\subsection{Remote Tool Service}

Motion-Dynamic Probe and Condition-Consistency Probe's VBench-based metrics (RAFT optical flow, AMT-S smoothness, DINO/CLIP/DreamSim consistency) run on a dedicated remote GPU service. The service caches results by (conditioning\_image, video) key to avoid redundant computation.

\section{Full Exploration and Inference Procedure}
Code is available at https://github.com/Chancc235/Memoria.

Algorithm~\ref{alg:Memoria} summarizes the complete execution flow. During exploration, each actionable failure may trigger repair before any rule is deployed; each prompt uses $G$ rollouts, each pairing initial and repaired videos under the same seed. Staged experience is consolidated every $H$ rollouts and after the final partial block. Each call returns both updated memory and the residual staging buffer: promoted or absorbed evidence is consumed, whereas unresolved evidence retains its existing count. During inference, memory is frozen, $G=1$, and repair requires a matching deployed rule with evidence count at least $n_{\min}$; we use $(G,H,n_{\min})=(4,64,5)$.

\begin{algorithm}[t]
\caption{Memoria Exploration and Inference}
\label{alg:Memoria}
\begin{algorithmic}[1]
\REQUIRE Prompt set $\mathcal{D}$, frozen generator $g$, initial memory $\mathcal{M}_0$, exploration flag $\mathrm{explore}$, rollout count $G$, consolidation interval $H$
\ENSURE Final videos and memory $\mathcal{M}$
\STATE $\mathcal{M}\leftarrow \mathcal{M}_0$, $\mathcal{S}_{\mathrm{tmp}}\leftarrow \emptyset$, $h\leftarrow 0$
\FOR{each $(\mathbf{c},\mathbf{p}_{\mathrm{user}})\in\mathcal{D}$}
    \STATE $\mathbf{p}_0\leftarrow \mathrm{InitialRewrite}(\mathbf{p}_{\mathrm{user}})$
    \STATE $\mathcal{K}\leftarrow \{1,\ldots,G\}$ if $\mathrm{explore}$ else $\{1\}$
    \FOR{each rollout $k\in\mathcal{K}$}
        \STATE sample seed $\xi_k$
        \STATE $\mathbf{V}_0^{(k)}\leftarrow g(\mathbf{c},\mathbf{p}_0;\xi_k)$
        \STATE $F_0^{(k)}\leftarrow \mathrm{AgenticDiagnosis}(\mathbf{c},\mathbf{p}_{\mathrm{user}},\mathbf{p}_0,\mathbf{V}_0^{(k)})$
        \STATE $\mathcal{A}_0^{(k)}\leftarrow \mathrm{ActionableFailures}(F_0^{(k)})$
        \IF{$\mathcal{A}_0^{(k)}=\emptyset$}
            \STATE $\mathbf{V}_{\mathrm{final}}\leftarrow \mathbf{V}_0^{(k)}$
        \ELSE
            \STATE $\mathbf{p}_1^{(k)}\leftarrow \mathrm{PromptRepair}(\mathbf{c},\mathbf{p}_{\mathrm{user}},\mathbf{p}_0,F_0^{(k)},\mathcal{M},\mathrm{explore})$
            \IF{a repaired prompt $\mathbf{p}_1^{(k)}$ is returned}
                \STATE $\mathbf{V}_1^{(k)}\leftarrow g(\mathbf{c},\mathbf{p}_1^{(k)};\xi_k)$
                \STATE $\mathbf{V}_{\mathrm{final}}\leftarrow \mathbf{V}_1^{(k)}$
                \IF{$\mathrm{explore}$}
                    \STATE $F_1^{(k)}\leftarrow \mathrm{AgenticDiagnosis}(\mathbf{c},\mathbf{p}_{\mathrm{user}},\mathbf{p}_1^{(k)},\mathbf{V}_1^{(k)})$
                    \STATE $e^{(k)}\leftarrow \mathrm{ComparativeInduction}(F_0^{(k)},F_1^{(k)},\mathbf{p}_0,\mathbf{p}_1^{(k)})$
                    \STATE $\mathcal{S}_{\mathrm{tmp}}\leftarrow \mathcal{S}_{\mathrm{tmp}}\cup\{e^{(k)}\}$
                \ENDIF
            \ELSE
                \STATE $\mathbf{V}_{\mathrm{final}}\leftarrow \mathbf{V}_0^{(k)}$
            \ENDIF
        \ENDIF
        \IF{$\mathrm{explore}$}
            \STATE $h\leftarrow h+1$
            \IF{$h=H$}
                \STATE $(\mathcal{M},\mathcal{S}_{\mathrm{tmp}})\leftarrow \mathrm{Consolidate}(\mathcal{M},\mathcal{S}_{\mathrm{tmp}})$
                \STATE $h\leftarrow 0$
            \ENDIF
        \ENDIF
    \ENDFOR
\ENDFOR
\IF{$\mathrm{explore}$ and $h>0$}
    \STATE $(\mathcal{M},\mathcal{S}_{\mathrm{tmp}})\leftarrow \mathrm{Consolidate}(\mathcal{M},\mathcal{S}_{\mathrm{tmp}})$
\ENDIF
\end{algorithmic}
\end{algorithm}

\paragraph{Exploration data selection and fixed splits.}
We construct the T2V and I2V exploration pools from VidProM and TIP-I2V, respectively. For both sources, we remove duplicate, empty, overly short or long, technical-parameter-only, and otherwise semantically uninformative prompts, then retain samples with identifiable subjects and observable actions or state changes. We sample across coarse semantic groups to reduce near-duplicate phrasing and preserve diversity; I2V samples must additionally contain a valid paired source image. This source-side curation uses prompt and image quality only, without generated-video outcomes.

Each reported modality run uses 896 exploration prompts under the fixed rollout and consolidation settings in Algorithm~\ref{alg:Memoria}. These prompts have no exact overlap with the full TC-Bench tests, whose T2V/I2V sizes are 150/120 and category counts are 52/56 Attribute, 47/46 Object, and 51/18 Background; the T2V exploration prompts likewise have no exact overlap with the 423-prompt StoryEval test set. The selected exploration prompts and test files are fixed rather than randomly resplit or rebalanced.

\end{document}